\documentclass[sigconf]{acmart}

\copyrightyear{2027}
\acmYear{2027}
\setcopyright{cc}
\setcctype{by}
\acmConference[HRI '27]{Proceedings of the 2027 ACM/IEEE International Conference on Human-Robot Interaction}{March 08--12, 2027}{Santa Clara, CA, USA}
\acmBooktitle{Proceedings of the 2027 ACM/IEEE International Conference on Human-Robot Interaction (HRI '27), March 08--12, 2027, Santa Clara, CA, USA}
\acmDOI{10.1145/3833868.3874519}
\acmISBN{979-8-4007-2893-8/2027/03}

\usepackage{tikz}
\usetikzlibrary{arrows.meta,positioning,calc}

\newcommand{\ud}[1]{\emph{#1}}
\newcommand{\src}[2]{\emph{Source: #1. UD: #2.}}
\newcommand{\nm}[1]{{\ttfamily\bfseries\footnotesize #1}}

\begin{document}

\title[Sharing the Sidewalk by Design]{Sharing the Sidewalk by Design: Exploring Universal Design Principles for Last-Mile Delivery Robots with and for People of Diverse Abilities}

\author{Omar Khan}
\authornote{Work done during an internship at Infosys.}
\affiliation{%
  \institution{Siebel School of Computing and Data Science}
  \institution{University of Illinois Urbana-Champaign}
  \city{Urbana}
  \state{Illinois}
  \country{USA}}
\email{mkhan259@illinois.edu}

\author{Rani Malhotra}
\affiliation{%
  \institution{Infosys}
  \city{Bengaluru}
  \country{India}}   
\email{rani.malhotra@infosys.com}

\renewcommand{\shortauthors}{Khan and Malhotra}

\begin{abstract}
Last-mile delivery robots (LMDRs) promise cheap, green, contactless delivery, but they do it on sidewalks: shared pedestrian infrastructure that people of all abilities depend on. Current robot designs largely assume a pedestrian who can see, hear, and step aside. We conducted four online focus groups with 14 participants of diverse abilities and disabilities to examine LMDR design through the lens of universal design (UD). The sample is small and weighted toward blind and low-vision participants, with no d/Deaf participants, so we treat the study as exploratory. Each session paired a described robot encounter with a facilitator-narrated web simulation in which the robot asks to pass, waits when told to, and passes when told it may. Using reflexive thematic analysis with the seven UD principles as an analytic lens, we identified seven themes spanning how participants read a robot's current cues, the burden those cues push onto pedestrians, and the communication they wanted instead. Our analysis suggests that four UD principles hold for LMDRs essentially as written and three strain: two because sidewalk bystanders never chose the product, and one because adapting to a bystander asks them to disclose. Three demands, temporal legibility, bystander standing, and privacy-preserving recognition, exceed the framework. We contribute this exploratory examination of UD for sidewalk delivery robots, an empirical account of how people of diverse abilities anticipate and reason about LMDR encounters as bystanders, and eight design recommendations, each tied to its evidence, for LMDR designers, operators, and the municipalities that permit them.
\end{abstract}



\maketitle

\section{Introduction}

Last-mile delivery robots (LMDRs) are knee-to-waist-height machines operated by companies such as Starship, Coco, and Serve Robotics, and they are becoming a daily presence on campuses, in downtowns, and in residential neighborhoods~\cite{jennings2019study,shin2024delivering}. They promise cheaper, greener, contactless delivery over the final stretch between a business and a front door~\cite{jennings2019study}. However, they do not exclusively travel on roads built for machines. They travel on sidewalks: shared, finite pedestrian infrastructure that people with disabilities have fought for decades to make and keep accessible~\cite{bennett2021accessibility}.

That distinction matters because sidewalk space is not distributed evenly, and every new claimant on the sidewalk renegotiates it~\cite{bennett2021accessibility,han2023robot}. Early evidence suggests LMDRs are not sharing it well. Blind and low-vision (BLV) pedestrians describe mutual confusion in robot encounters (``I was confused by it; it was confused by me'')~\cite{bhat2022confused}, while people with motor disabilities report robots blocking curb cuts, forcing detours, and taking up the path their mobility depends on~\cite{bennett2021accessibility,han2023robot}. Observational and video-based studies confirm that these are not edge cases: negotiation failures, path blocking, and ambiguous robot behavior recur across deployments and cities~\cite{gehrke2023observed,pelikan2024encountering,weinberg2023sharing,yu2024understanding}.

This literature remains largely diagnostic: it documents access conflicts, and for whom, but offers little guidance on how robots themselves should be redesigned~\cite{abrams2020field,han2024codesign,schneider2024starship,song2025exploring}. Where recommendations exist, they tend to be disability-specific (e.g., for blind pedestrians~\cite{bhat2022confused} or wheelchair users~\cite{han2023robot}) or interaction-specific (e.g., external interfaces for signaling intent~\cite{heisel2024pedestrian,kannan2021external}).

What is missing is a unifying design lens, one that treats the full range of bodies, senses, and supports on the sidewalk as the baseline, rather than as accommodation cases. Universal design (UD)~\cite{connell1997principles,story1998universal} offers that lens: it emerged from the built pedestrian environment, curb cuts, ramps, doorways, that LMDRs now occupy~\cite{hamraie2017building,steinfeld2012universal}. Little prior work has systematically examined how UD principles map onto, strain against, or must be extended for LMDR design.

To address this gap, we conducted four online focus groups with 14 participants of diverse abilities and disabilities. Each session paired a described encounter, in which a delivery robot comes up behind a pedestrian and beeps, with a facilitator-narrated web simulation in which the same robot flashes a light, asks aloud to pass, waits when told to, and passes when told it may.

We ask how bystanders with diverse abilities perceive and interpret a robot's current intent and yielding cues (RQ1), how current interaction designs shift physical effort, risk, or interpretive burden onto disabled bystanders (RQ2), and what multimodal signaling would make a robot's intent perceivable and interpretable regardless of sensory or mobility ability (RQ3).

We contribute (1) an exploratory examination of where universal design principles hold, strain, and require extension for LMDRs; (2) an empirical account of how people of diverse abilities anticipate, interpret, and reason about LMDRs as bystanders, elicited through a described encounter and a simulated one; and (3) eight design recommendations for LMDR designers, operators, and municipalities. The cross-disability makeup of our groups is the method that made the strain points visible, not a contribution in itself; Theme 4 is the clearest case. Our sample is small and uneven (Section~\ref{sec:limitations}), so we offer all three as exploratory design directions, not as claims that generalize across disability groups.

\section{Related Work}

\subsection{Last-Mile Delivery Robots in Public Space}

Early research on LMDRs focused on efficiency: analyses modeled their potential to reduce freight costs and vehicle trips over the final delivery leg~\cite{jennings2019study}. Field observations then documented delivery robots misjudging shared space with pedestrians and cyclists~\cite{weinberg2023sharing} and quantified yielding failures and blocked paths~\cite{abrams2020field,gehrke2023observed}. Analyses of online videos cataloged the workarounds people improvise around robots~\cite{yu2024understanding}, and ethnomethodological work has examined the interactional work an encounter with an autonomous robot requires~\cite{pelikan2024encountering}. A second thread finds broadly positive but conditional attitudes, with safety and congestion as recurring concerns~\cite{du2024understanding,shin2024delivering} and ambivalence in campus deployments~\cite{schneider2024starship}. Open questions remain about robot labor and prosocial norms~\cite{cheon2025hello,cheon2026robot,chi2024more,chi2024should}. Methodologically, this literature has moved from observation toward elicitation~\cite{vroon2020context}.

Across this work, however, the pedestrian is largely assumed to be sighted, ambulatory, and unencumbered. When disability appears, it is typically noted in passing rather than centered in initial research and design.

\subsection{Disability, Accessibility, and Robots in Pedestrian Space}

Sidewalks are not neutral ground. Micromobility devices, and by extension delivery robots, compete for space that disabled pedestrians depend on~\cite{bennett2021accessibility}. Bhat and Zhao document mutual illegibility: robots' silent, visually signaled behaviors are inaccessible to BLV pedestrians, and BLV pedestrians' navigation practices are illegible to robots~\cite{bhat2022confused}. Han et al.\ show that robots occupying curb cuts and narrow clear widths can strand wheelchair and mobility-device users~\cite{han2023robot}.

Encouragingly, this literature has begun moving from documentation toward participation. Han et al.\ brought people with mobility disabilities and robotics practitioners into co-design~\cite{han2024codesign}, and Song et al.\ extended participatory design to the bystander perspective~\cite{song2025exploring}. Assistive robotics has designed navigation robots with BLV people rather than for them~\cite{azenkot2016enabling,guerreiro2019cabot}. Work on autonomous vehicles shows that disabled users' trust hinges on control and information access, not autonomy alone~\cite{brewer2018understanding}, and safety analyses add that mobile robots pose distinct physical risks to people who cannot quickly detect or evade them~\cite{salvini2022safety}.

However, existing studies largely proceed disability by disability, mirroring the accommodation logic that universal design set out to replace. Cross-disability elicitation, in which people with different bodies, senses, and supports reason together about a shared technology, remains rare in the LMDR literature; our focus group design takes it as a starting point.

\subsection{Communicating Robot Intent on the Sidewalk}
\label{sec:rw-intent}

A parallel literature approaches this problem from the robot's perspective: how should an LMDR communicate what it is about to do? Work on external human--machine interfaces (eHMIs) has prototyped displays through which robots express navigation intent~\cite{kannan2021external} and compared external interface designs for sidewalk delivery robots~\cite{heisel2024pedestrian}. Others have examined whether robot gaze cues can regulate pedestrian negotiation the way human gaze does~\cite{abrams2020field,jakobowsky2024gaze}. Work on delivery drones has tested visual cues for communicating intent~\cite{lingam2025human,lingam2026delivery}, and field work has explored making robot uncertainty legible to bystanders~\cite{yu2025peek}.

This work establishes an insight we build on directly: legibility is a designable property of the robot, not a burden on the pedestrian. However, the solution space to date is largely visual, screens, lights, gaze, projected cues. An eHMI that resolves ambiguity for sighted pedestrians does nothing for the BLV pedestrians who reported the deepest confusion in robot encounters~\cite{bhat2022confused}, and evaluations of these interfaces rarely include disabled participants at all. Under \ud{equitable use}, the first principle of universal design, multimodal legibility is not an accessibility feature; it is the definition of a working eHMI.

\subsection{Universal Design and Allied Frameworks in Accessible Computing}
\label{sec:rw-ud}

Universal design, ``the design of products and environments to be usable by all people, to the greatest extent possible, without the need for adaptation or specialized design'', was codified in seven principles by Connell et al.\ at the Center for Universal Design~\cite{connell1997principles,story1998universal}: \ud{equitable use}, \ud{flexibility in use}, \ud{simple and intuitive use}, \ud{perceptible information}, \ud{tolerance for error}, \ud{low physical effort}, and \ud{size and space for approach and use}.

Within accessible computing, UD has been both foundational and contested. Ability-based design reorients the question from designing for a universal user to adapting systems to what each person can do~\cite{wobbrock2011ability,wobbrock2018ability}. Disability studies scholars caution that universalist framings can flatten disabled people's distinct experiences and displace their expertise~\cite{mankoff2010disability}. Design justice sharpens that critique by insisting that affected communities lead the design process~\cite{costanza2020design}, as do practitioner critiques of ``disability dongles'', solutions to problems disabled people never prioritized~\cite{jackson2022disability}. We take these critiques seriously rather than treating UD as settled doctrine. We did not hand participants the seven principles to deliberate over. We asked them about a robot and used the principles afterward as an analytic vocabulary for reading what they said, staying alert to where their expertise exceeded, contradicted, or reprioritized the framework~\cite{ladner2015design}.

\section{Methods}

\subsection{Positionality}

The first author is a doctoral candidate with low vision, bringing with them extensive disability community involvement and prior accessibility work; the second author is a researcher within a robotics/automation context at the host organization for this study. The study and its objectives were iteratively developed by both parties, with the acknowledgment that it would serve as a starting point for exploring universal design principles and their integration in LMDRs.

\subsection{Study Design Overview}

We conducted four semi-structured online focus groups with 14 participants in total (two to five participants per group), preceded by a screening survey. We chose focus groups over individual interviews for a reason central to our research questions: universal design is a claim about designing across difference, and focus groups put people with differing needs in direct conversation~\cite{krueger2015focus,lazar2017research}.

We deliberately kept groups small. ``Mini'' focus groups~\cite{krueger2015focus} give each participant more speaking time and ease turn-taking for participants contributing via captions, screen readers, or communication devices. The smallest group, of two, was a result of scheduling attrition rather than design. We ran sessions over Zoom, both for geographic reach and because remote participation is itself an access feature~\cite{mack2021what}.

\subsection{Recruitment and Screening Survey}
\label{sec:recruitment}

We recruited participants through disability community networks, including the AccessComputing and AccessSTEM listservs via the DO-IT Center at the University of Washington, the American Foundation for the Blind, the American Council of the Blind, and the National Federation of the Blind. We also encouraged participants to share the call with their own networks, a form of snowball sampling. The call described the study, compensation, and available accommodations, and linked to a screening survey.

These channels shaped who took part. Three of them are blindness organizations, and none is a d/Deaf or hard-of-hearing organization. Sessions offered live captioning and chat participation, so the format did not exclude d/Deaf participants; our recruitment did.

The screening survey captured demographics, disability and assistive technology context, how participants navigate public sidewalks, prior encounters with LMDRs, and accommodation needs. Participants had to be 18 or older and have personal experience navigating public sidewalks, independently or by directing their own travel with support. We deliberately did not require prior LMDR encounters: prospective bystanders' anticipations of a technology are design-relevant data, particularly for deployments that have not yet reached every community~\cite{shin2024delivering}. We used screening responses to compose groups that were heterogeneous in disability and navigation context.

\subsection{Participants}
\label{sec:participants}

Fourteen participants (6 women, 8 men) took part across four focus groups (G1: three participants; G2: four; G3: two; G4: five). Participants ranged in age from 18 to 75 and navigated sidewalks in differing ways (Table~\ref{tab:participants}). The sample is uneven. Six participants were blind or had low vision (P2--P7), two of whom described traveling with a white cane (P2, P3), and four disclosed no disability (P9, P11, P12, P13). One participant each described being neurodivergent and sensitive to loud sound (P1), relying on audible pedestrian signals at intersections (P8), having a motor disability (P10), and having a chronic, cognitive disability (P14).

Six participants (P1, P5, P6, P9, P12, P14) had encountered an LMDR before the study, most only occasionally; eight had not. P9 had walked past a flag-topped robot in Chicago and initially mistook it for ``a kid running with a bag''. Each participant received \$25 USD as a token of appreciation.

\begin{table}[t]
  \caption{Participant demographics and sidewalk navigation context.}
  \label{tab:participants}
  \small
  \setlength{\tabcolsep}{3.5pt}
  \begin{tabular}{@{}llllp{2.95cm}l@{}}
    \toprule
    ID & Grp & Age & Gender & Disability / sidewalk navigation & Prior LMDR \\
    \midrule
    P1  & G1 & 18--24 & Man   & Neurodivergent; loud-sound sensitive & Yes \\
    P2  & G1 & 25--34 & Man   & Blind; white cane & No \\
    P3  & G1 & 25--34 & Man   & Blind; white cane & No \\
    P4  & G2 & 35--44 & Woman & Blind & No \\
    P5  & G2 & 35--44 & Man   & Blind & Yes \\
    P6  & G2 & 25--34 & Man   & Blind & Yes \\
    P7  & G2 & 35--44 & Woman & Low vision & No \\
    P8  & G3 & 65+    & Woman & Relies on audible pedestrian signals & No \\
    P9  & G3 & 25--34 & Woman & None disclosed & Yes \\
    P10 & G4 & 55--64 & Man   & Motor disability & No \\
    P11 & G4 & 45--54 & Woman & None disclosed & No \\
    P12 & G4 & 18--24 & Man   & None disclosed & Yes \\
    P13 & G4 & 18--24 & Man   & None disclosed & No \\
    P14 & G4 & 25--34 & Woman & Chronic, cognitive disability & Yes \\
    \bottomrule
  \end{tabular}
\end{table}

\subsection{Focus Group Protocol}
\label{sec:protocol}

Sessions lasted 40--65 minutes and were conducted online with live captioning; participants could contribute by voice or chat, which the facilitator monitored throughout. Ground rules asked that one person speak at a time so the captioner could keep up. Because not every participant had seen an LMDR, each session opened with a working definition of one. Sessions were facilitated by the first author, audio- and video-recorded with consent, and transcribed for analysis. Each session was organized around a single scenario, presented in two parts and anchored by a fictional pedestrian: Carol, an elderly woman using a walker, traveling on a sidewalk beside a busy road at lunchtime on a sunny, noisy day. All visual materials were verbally described in full, so that no participant depended on seeing the screen.

We split the scenario into two parts on purpose. Part~1's beep was deliberately a presence-only cue: the minimal signal a robot can give, and the kind of ambiguous behavior prior work reports from deployed robots~\cite{bhat2022confused,gehrke2023observed,weinberg2023sharing,yu2024understanding}. It elicited participants' baseline reading of current robot behavior before any proposed design shaped it (RQ1, RQ2). Part~2 then introduced intent-bearing multimodal cues and a yield, so that all groups critiqued the same exchange (RQ3). Themes 1--3 came largely from Part~1; Themes 5--7, including request pressure and the waiting contract, required a robot that spoke and waited.

\textbf{Part 1: The ambiguous encounter.} After describing their prior familiarity with LMDRs, participants heard the scenario's opening: a waist-high delivery robot comes up quickly behind Carol and beeps, and Carol glances back, unsure whether the beep means stop, move aside, or that the robot is about to pass, and on which side. Discussion probed participants' initial reactions in Carol's position, what the robot should do to signal its intent, how they would want to communicate back to it, and what it should do when it misreads that communication. Participants who had encountered a real LMDR were asked whether anything like this had happened to them.

\begin{figure}[t]
  \centering
  \includegraphics[width=\columnwidth,alt={Screenshot of the simulation: Carol, using a walker, on a sidewalk with a delivery robot behind her, a facilitator menu at the top, and a transcript panel at the bottom left.}]{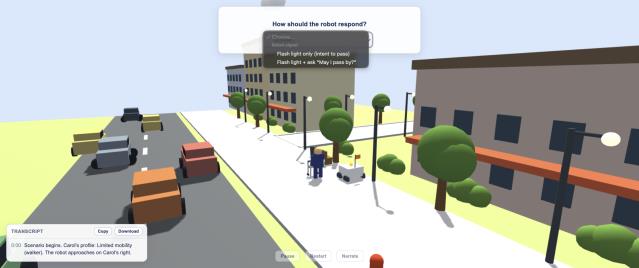}
  \\[2pt]
  \includegraphics[width=\columnwidth,alt={Screenshot of the same scene after the robot has signaled: a banner at the top reads Carol responds, and the transcript panel lists the robot's flash and Carol's reply.}]{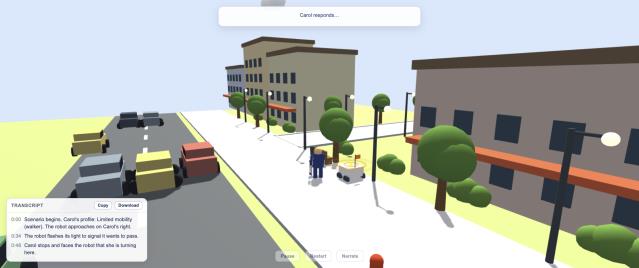}
  \caption{The Part 2 simulation. (top) The robot approaches Carol from behind, flashes its light, and asks to pass. (bottom) Told to wait, the robot holds position until Carol leaves its field of view, then continues its own path.}
  \Description{Two screenshots of a low-polygon 3D street scene. A sidewalk runs between a road with parked cars on the left and buildings and trees on the right. Carol, a pedestrian with a walker, is on the sidewalk with a small white delivery robot directly behind her. In the top screenshot, a facilitator menu at the top of the screen asks ``How should the robot respond?'' with the options ``Flash light only (intent to pass)'' and ``Flash light + ask `May I pass by?'\,'', and a transcript panel at the bottom left reads ``Scenario begins. Carol's profile: Limited mobility (walker). The robot approaches on Carol's right.'' In the bottom screenshot, the banner reads ``Carol responds'' and the transcript panel adds that the robot flashes its light to signal it wants to pass and that Carol stops, faces the robot, and says she is turning here.}
  \label{fig:sim}
\end{figure}

\begin{figure*}[t]
  \centering
  \begin{tikzpicture}[
      font=\sffamily\scriptsize,
      >={Latex[length=5pt,width=4pt]},
      state/.style={draw, rounded corners=3pt, line width=0.6pt, align=center,
                    text width=2.36cm, minimum height=1.55cm, inner sep=2pt},
      input/.style={state, dashed, fill=black!7},
      lbl/.style={align=left, inner sep=1.5pt},
      edge/.style={->, line width=0.6pt}]

    \node[input] (setup)  at (1.275,0)  {\nm{SETUP}\\[1pt]Facilitator picks Carol's mobility profile and the robot's approach side};
    \node[state] (appr)   at (4.275,0)  {\nm{APPROACH}\\[1pt]Robot drives up behind Carol and stops at a safe standoff distance};
    \node[input] (rturn)  at (7.275,0)  {\nm{ROBOT\_TURN}\\[1pt]Facilitator picks the robot's signal:\\R1 flash light only\\R2 flash + ask};
    \node[state] (ract)   at (10.275,0) {\nm{ROBOT\_ACTING}\\[1pt]Light flashes; with R2 the robot asks aloud ``May I pass by?''};
    \node[input] (cturn)  at (13.275,0) {\nm{CAROL\_TURN}\\[1pt]Facilitator composes Carol's reply: message $\times$ channels (gesture, speech, gaze, stop, nod)};
    \node[state] (cact)   at (16.275,0) {\nm{CAROL\_ACTING}\\[1pt]Carol turns toward the robot and gestures / speaks her reply};

    \draw[edge] (setup) -- (appr);
    \draw[edge] (appr)  -- (rturn);
    \draw[edge] (rturn) -- (ract);
    \draw[edge] (ract)  -- (cturn);
    \draw[edge] (cturn) -- (cact);

    \node[state, text width=4.0cm, minimum height=1.45cm] (wait) at (8.35,-2.42)
      {\nm{WAIT\_CLEAR}\\[1pt]Robot holds position while Carol walks on and turns down the side street; robot never swerves, changes lane, or follows};
    \node[state, text width=3.3cm, minimum height=1.45cm] (pass) at (12.5,-2.42)
      {\nm{PASSING}\\[1pt]Robot drives straight past Carol now, light flashing, in its own lane; Carol continues to her corner};
    \node[draw, circle, line width=0.6pt, align=center, minimum size=1.5cm, inner sep=0.5pt] (done) at (16.275,-2.42)
      {\nm{DONE}\\Restart\\$\rightarrow$ SETUP};

    \draw[line width=0.6pt] (cact.south) -- (16.275,-1.2) node[pos=0.5, right, lbl, font=\sffamily\scriptsize\itshape] {reply};
    \draw[line width=0.6pt] (16.275,-1.2) -- (8.35,-1.2);
    \draw[edge] (8.35,-1.2) -- (wait.north);
    \draw[edge] (12.5,-1.2) -- (pass.north);
    \node[lbl, anchor=west] at (12.58,-1.43) {``go ahead''};
    \node[lbl, anchor=east] at ($(wait.west)+(-0.12,0)$)
      {Replies that lead to WAIT\_CLEAR:\\
       ``wait'' $\rightarrow$ robot: ``Okay, no problem!''\\
       ``I'm turning here'' $\rightarrow$ robot: ``Got it --- after you!''\\
       no clear response $\rightarrow$ robot yields silently (safe default)};

    \draw[edge] (pass) -- (done) node[midway, above, lbl, align=center] {robot past\\corner};
    \draw[edge] (wait.south) -- ++(0,-0.3) -| (done.south);
    \node[lbl, anchor=north east] at ($(done.south |- wait.south)+(1.2,-0.33)$)
      {Carol out of the robot's FOV cone and separation $\geq$ safe distance ($\sim$6 ft) $\rightarrow$ robot continues straight, then done};
  \end{tikzpicture}
  \caption{The finite-state machine driving the simulated robot. Dashed boxes take facilitator input; solid boxes run automatically. Every group saw both outcomes, WAIT\_CLEAR and then PASSING.}
  \Description{A flowchart of the simulation's finite-state machine. Six states run left to right: SETUP (facilitator picks Carol's mobility profile and the robot's approach side), APPROACH (robot drives up behind Carol and stops at a safe standoff distance), ROBOT_TURN (facilitator picks the robot's signal, either flash light only or flash plus ask), ROBOT_ACTING (light flashes, and with flash plus ask the robot asks aloud ``May I pass by?''), CAROL_TURN (facilitator composes Carol's reply as a message across the channels gesture, speech, gaze, stop, and nod), and CAROL_ACTING (Carol turns toward the robot and gestures or speaks her reply). SETUP, ROBOT_TURN, and CAROL_TURN are drawn with dashed borders to mark facilitator input; the other states have solid borders and run automatically, with every transition announced via an ARIA live region and logged to the transcript. From CAROL_ACTING the reply branches two ways. If Carol says ``wait'' (robot answers ``Okay, no problem!''), says ``I'm turning here'' (robot answers ``Got it, after you!''), or gives no clear response (robot yields silently as a safe default), the machine enters WAIT_CLEAR: the robot holds position while Carol walks on and turns down the side street, and never swerves, changes lane, or follows. If Carol says ``go ahead'', the machine enters PASSING: the robot drives straight past Carol with its light flashing, in its own lane, and Carol continues to her corner. Both lead to DONE, from which the simulation can restart at SETUP. WAIT_CLEAR ends when Carol is out of the robot's field-of-view cone and separation is at least a safe distance of about six feet, after which the robot continues straight; PASSING ends when the robot is past the corner.}
  \label{fig:fsm}
\end{figure*}
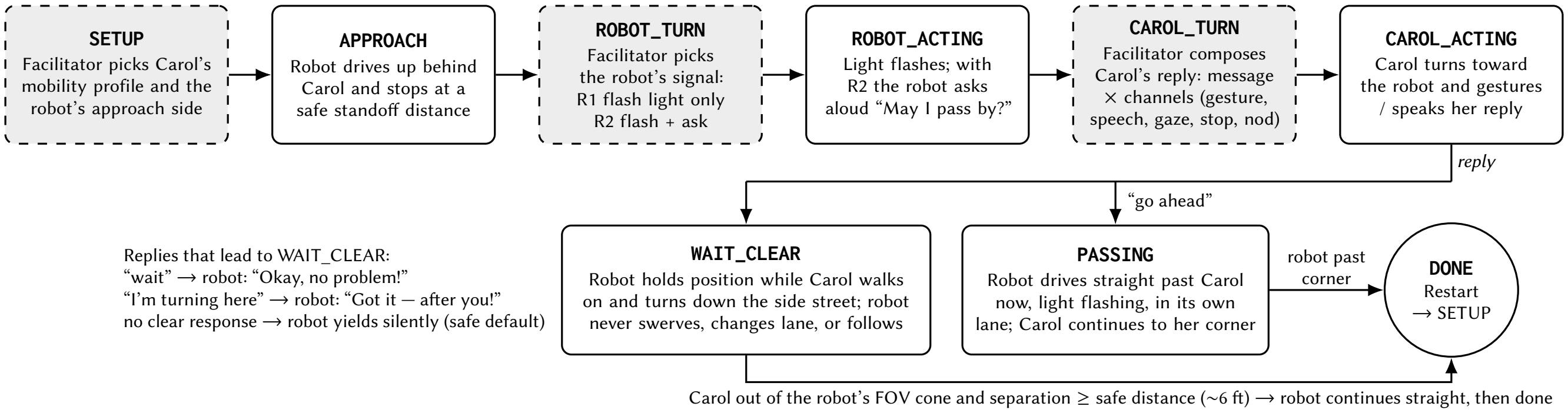

\textbf{Part 2: The multimodal exchange.} The facilitator then played a browser-based simulation of the same encounter (Figure~\ref{fig:sim}), screensharing it while narrating every on-screen event aloud and providing an audio description of each scene. In the simulated exchange, the robot approaches Carol from behind on her right, flashes a light on its top surface, and asks aloud, ``May I pass by?'' Carol says ``wait''; the robot responds ``Okay, no problem'' and holds position until she turns onto a side street and leaves its field of view, then continues along its original path without following her. The facilitator then ran the second branch, in which Carol tells the robot to go ahead and it passes immediately. Every group saw both branches in the same facilitator-advanced sequence; the remaining branch points in Figure~\ref{fig:fsm} are internal states of the simulation, not alternative stimuli. Discussion probed whether these cues would reach participants and convey intent, the value of the light relative to speech, and which of Carol's non-verbal responses, a gesture, a head shake, the robot should be trusted to read. A closing prompt asked what one thing participants would change.

We built the simulation with Three.js. A finite-state machine drives the robot's behavior (Figure~\ref{fig:fsm}); every state change is announced through screen-reader-compatible ARIA live regions, and the simulation offers a reduced-motion mode. The facilitator advanced it manually, so participants did not need to operate it themselves.

\subsection{Data Analysis}
\label{sec:analysis}

We analyzed transcripts using reflexive thematic analysis~\cite{braun2006using}, proceeding in two coordinated passes. First, an inductive pass coded participants' experiences, concerns, and recommendations from the ground up, staying close to participants' own language. Second, a deductive pass mapped codes onto the seven UD principles. In that pass we attended to where participants' articulated needs were well captured by a principle, where they strained its framing, and where they exceeded the framework entirely. Section~\ref{sec:ud} states the criteria for each. Session transcripts were generated by Zoom's automatic speech recognition. All quoted material was verified against session audio and lightly edited for readability (removing false starts and filler) without altering meaning. The first author conducted open coding and memoing, and refined themes in twice-weekly discussion with the second author. Consistent with reflexive thematic analysis, we did not compute inter-rater reliability~\cite{braun2019reflecting}.

\subsection{Ethics}

The study was reviewed and approved by our institution's Institutional Review Board. Participants provided informed consent prior to their session, including consent to recording, and could decline any question or leave at any time without affecting compensation. All data was stored on password-protected machines accessible only to the research team. Participants are identified here by ID (P1--P14) and group (G1--G4).

\section{Findings}
\label{sec:findings}

Our analysis identified seven themes, presented in order in Sections~\ref{sec:t1}--\ref{sec:t7}. Themes 1--2 speak primarily to RQ1, Themes 3--4 to RQ2, and Themes 5--7 to RQ3. Because eight of 14 participants had never encountered an LMDR, each theme opens with its source (the Part~1 described encounter, the Part~2 simulation, or a prior encounter) and the UD principles it bears on. Unless marked as a prior encounter, a quote is a reaction to the scenario: an anticipation, not a report of use.

\subsection{Current Cues Signal Presence, Not Purpose}
\label{sec:t1}

\src{Part~1; one prior encounter (P9)}{perceptible information; simple and intuitive use} Across groups, the described beep failed at the same point: participants heard it as telling them something was there, and nothing more. P1 (G1) put it flatly: ``Beeping doesn't even say intent, beeping just says you're there.'' P7 (G2) unpacked the interpretive scramble the beep sets off: ``Is it beeping to let me know it's there? Is it beeping to say stop? \ldots{} how do I know how it's gonna pass? What's happening with it?'' P9 (G3), the one participant in the group who had actually walked past a delivery robot, described the same gap from experience: ``I'm mostly unsure what their next step is \ldots{} a beep, but what does that mean?''

The ambiguity is spatial as well as semantic. P3 (G1), a blind white cane user, noted that resolving that the robot wants to pass leaves the harder half undone: ``For it to pass on one side, I would have to figure out which side to move to so that there would be room for it to pass.'' Participants who proposed richer beep vocabularies immediately ran into their cost. P1 described: ``You can do different types of beeps to maybe try to infer intent, but then you'd have to learn where all those beeps are, and that's just one new thing to study.'' Mapped onto UD, this is a failure of \ud{perceptible information} at the semantic level: the signal is detectable but not decodable.

\subsection{Context-Dependent Reactions}
\label{sec:t2}

\src{Part~1}{simple and intuitive use} Asked to imagine themselves in Carol's position, participants' first responses in G1 and G2 were nearly one-word, ``scared'' (P1), ``alarmed'' (P4), ``annoyed'' (P5), spanning fear to irritation. G3 and G4 added the other half of the picture: the robot competing for attention and losing. P8 said they ``would turn around and see what it was.'' But at a corner where they are already watching lights and traffic, they would be ``more interested in figuring out how I was going to cross the street'' and ``more concerned with safety''; the robot would get whatever attention was left over. P9 was blunter: ``if I am in a hurry, then I probably would not pay a lot of attention to the beeping at all.'' Whether the reaction is alarm or a shrug, the cause is the same, and P12 (G4) named it: ``She's not handed a set of rules saying, if you encounter this, do this.'' Without conventions, every encounter is improvised.

Participants also made clear that the terms of the encounter are set by context. P13 (G4) would tolerate being beeped at in ``downtown Chicago, where there are a lot of people, a lot of activity,'' but not on a quiet residential street. P14 (G4) pointed to sidewalks that are ``already very tight,'' worrying the robot wouldn't ``respect that I can possibly not be able to move.'' P7 and P9 both returned to noise: the busy road that motivates an audio cue is the same one that drowns it out.

\subsection{The (Misplaced) Burden of Ambiguity on Pedestrians}
\label{sec:t3}

\src{Part~1}{low physical effort} When the robot's intent is unclear, the pedestrian absorbs the difference, physically, interpretively, or both. P1 (G1) and P14 reached for evasion, doubting they would even have time to react. P3 (G1) described the same move as reflex rather than choice: ``I'll just reflexively move out of the way. Maybe that's not the most productive response, but it's habitual.'' P9 (G3) described the interpretive version of the same work, the urge to interrogate the machine: ``when you run into something on the street, even a stray cat, it's human nature to say, what do you want? \ldots{} But with a robot, you just don't know its intention, if it has the intention at all.''

When the robot misreads a person, the repair work also lands on the person. P9 would ``reword, paraphrase what I'm trying to say, and if that still does not give me a good response \ldots{} I might just not communicate at all and go about my life,'' and P8 agreed. Disengaging is a burden too. It forces the pedestrian, not the robot, to give up on the exchange.

P2 (G1), a blind cane user, refused the transfer outright, and his refusal names the principle at stake: ``Sidewalks are supposed to be for pedestrians \ldots{} it's not for me to negotiate that, it's for that robot to find its way.'' The burden is also sensory. P1, who described being sensitive to loud noise, set a floor for any audio cue: ``If it's gonna beep, it can't be ear-piercing. You want people to hear you; you don't have to be ear-piercing for people to hear you.'' In UD terms, current LMDR behavior violates \ud{low physical effort} in an unusual direction: the effort is imposed on people who never chose to use the product at all.

\subsection{Redundancy as a Baseline}
\label{sec:t4}

\src{Part~2}{equitable use; perceptible information} That one size does not fit all is well established in accessible computing~\cite{wobbrock2011ability,wobbrock2018ability}. Participants converged on it from opposite sensory positions, and attached a condition. P3 (G1) noted ``I'm not able to see, so I would rely on the hearing cue, and I imagine the reverse might also be the case for someone who would not hear the cue but could use the lights.'' P8, asked about the flashing light in Part~2, gave both halves of the potential encounter: ``If you're deaf, you won't be able to hear it. And if it's behind you, you also won't be able to see the light.'' P1 stated the general rule: ``Some people can see, but they can't hear. Some people can hear, but they can't see. So having those multiple methods is nice'' and added the situational case that redundancy serves everyone: ``If it's behind you, you're not gonna see the light; that's what that auditory thing's for.''

Participants also marked the limits of redundancy. P3 observed that ``there is probably some portion of the population that does not see or hear,'' for whom light-plus-speech still fails, and cautioned that multiple cues could become overwhelming. A channel that is present is also not necessarily meaningful. P9 (G3) could not picture what a light was supposed to tell them at all: ``I can't really imagine how you're going to communicate with me in light.''

This is \ud{equitable use} stated from lived experience. A cue delivered on one channel is not an accessibility gap at the margins; rather, it excludes someone in every encounter. A second channel only helps if it carries the same message.

\subsection{Mapping Existing Social Conventions to Robot Encounters}
\label{sec:t5}

\src{Parts~1 and~2}{simple and intuitive use; tolerance for error; low physical effort} Asked what the robot should do instead, participants did not invent new machinery; they reached for conventions people already know. P7 offered two: the elevator's tone grammar (``one ding for going up and two dings for going down \ldots{} two tones, it's going on the left'') and the cyclist's call-out (``they'll come up behind me and say, passing on the right''). P10 (G4) reached for the accessible pedestrian signal, which is ``so much easier when it says you are free to cross this street,'' and wanted the robot to ``use some preset words.'' P9 pointed at the robot's own top surface as room for ``a display to say, stopping for you to pass, or can you yield the way \ldots{} instead of assuming about human behavior.'' P2 generalized the strategy: ``I'm thinking of what another human being in a shared space like sidewalks could do and trying to replicate that.''

Participants extended the same logic to repair. When the robot errs, they wanted the recovery a person would offer. P2 questioned: ``What would happen if a human being [bumped] into me? You just apologize \ldots{} maybe check if the other person is okay.'' P7 wanted the robot to close the loop by echoing its interpretation, ``if it thought you said stop, it would say waiting, or I will wait''. G3 independently landed on acknowledgment as the one thing they would add: ``if you say no, if it would respond verbally saying okay \ldots{} just so that it acknowledges what your choice was.'' P3 preferred ``apologize-and-continue'' to interrogation, saying it ``would feel more natural than entering a loop of waiting for more input to continue.''

Both G3 participants judged the Part~2 exchange more effective than the beep, ``communicating in human language is more effective than just a plain beeping sound'' (P9). But P9 also surfaced a cost of borrowing human conventions that no other participant raised: they come with human obligations. The robot's ``May I pass by?'' struck them as a question they were not free to refuse: ``what if I say no? It just sounds really mean. I don't want to be mean to a robot. But if I say yes, then I don't know what to expect coming from the robot.'' They traced the pressure to ordinary sidewalk manners: ``if someone says, hey, may I have the way, you usually say yes. It feels bad to say no \ldots{} I feel like I kind of have to say yes, because they politely ask.'' Then they questioned it: ``maybe I should stop treating robots that talk as humans, but maybe that's the solution?'' A polite request reads as a request, and a person who yields to be polite has been moved off the sidewalk just as surely as one who was beeped at.

\subsection{Beyond the Pedestrian--Robot Exchange}
\label{sec:t6}

\src{Part~2}{size and space for approach and use; temporal legibility (extension)} The Part~2 exchange resolved the pass request and immediately exposed what it had not resolved. P5 raised concerns with the robot's response time: ``How long will it wait, or what would it wait for\ldots{}that's kind of unclear.'' P9 reasoned toward a fix and drafted the missing announcement themselves: ``Carol actually doesn't know what the robot will do and how long the robot will pause. If the robot gave a more detailed plan, I will only move after 30 seconds, or after you're no longer in sight, it will at least help Carol feel more prepared about whether the robot's going to catch up on her again.'' Terms are spatial as well as temporal. P11 (G4) wanted to know ``which side they would choose to pass you on \ldots{} and how they would get around you,'' and whether they ``should stand still while it passes.'' P9 noted that the ``no'' case is the easy one, ``as long as it recognizes, yes, I shall not move''. The uncertainty concentrates on ``yes'', where the robot is about to move and its direction is unknown.

P3 turned the question outward, noting that a robot holding position for one person becomes ``an obstacle in the sidewalk for other people,'' and in a crowd, there is no obvious way to signal whom it is waiting for. P9 saw the same failure from the robot's side: ``what exactly is the robot going to do if Carol says wait, does that mean it will stop until all the pedestrians clear the street? \ldots{} they might be stuck there for a really long time.'' Participants were describing something the exchange never established: a contract with terms. What the robot will do, on which side, for how long, for whom, and what happens when the terms run out.

\subsection{Recognizing Pedestrian Needs}
\label{sec:t7}

\src{largely Part~2}{flexibility in use; size and space for approach and use; bystander standing and privacy-preserving recognition (extensions)} Participants wanted the robot to meet them where they are, and they disagreed productively about how. P2 imagined recognition of assistive context, ``what if the robot is able to detect a white cane user versus somebody using a guide dog or a wheelchair, and tailor a little bit to that'', up to and including carrying ``an RFID or a QR code on my cane'' that broadcasts his needs. P1 endorsed the goal but relocated the mechanism to the robot's own senses: ``Maybe it has a camera, and it can just see that you have a walker.'' P1 also insisted any gestures the robot understands ``have to be ones that you don't have to know; things you might instinctively do, like waving your hand back and forth.'' P8 made the case for onboard recognition concrete, and physical: ``if you have a cane that's out in front of you, is it going to recognize that? Or if you have a walker \ldots{} sometimes the walkers can be in front of you by a foot or something. Will it recognize the metal struts on the walker?'' If not, the aid itself becomes ``kind of a tripping hazard,'' and ``you could bang into it as much as it could bang into you.''

Participants also marked the limits of what they would trust the robot to recognize. P9 was ``relatively pessimistic'' about anything ``that needs to be processed by sensors,'' assuming ``there is always a chance that the robot's going to get it wrong.'' Their most reliable channel was the least sophisticated, ``a gigantic button, yes or no'' on the robot itself, though by the time you are close enough to touch it the robot has already passed. P8, who was equally skeptical, raised a further recognition problem for a multilingual city: ``it would probably be hard for a robot to cycle through different languages. I wonder if some kind of set of international signs would have to be created.''

P1 supplied the security counterweight, from professional experience: ``If you give a human an entryway into a system \ldots{} it can lead to some dangers,'' from leaked personal information to hijacking. Recognition should therefore run on sensors, not on input channels an attacker can use. P3 flagged the privacy edge from another side: a robot announcing street-level destinations ``maybe would be a privacy risk, depending, if that was close to the delivery location.'' Participants also identified the one signal that requires no performance at all. P7 judged ``Carol just keeps walking'' the cue a robot is ``most likely to interpret correctly,'' with P5 and P6 agreeing: continuing on your way is itself an answer, and the robot should read it as one.

\begin{table*}[t]
  \caption{Design recommendations and their evidence. $\dagger$:~untested with d/Deaf and hard-of-hearing pedestrians.}
  \label{tab:recs}
  \small
  \begin{tabular}{@{}lp{9.9cm}lp{3.3cm}p{1.75cm}@{}}
    \toprule
    \# & Recommendation & Themes & UD principle or extension & Participants \\
    \midrule
    1$\dagger$ & \textbf{Pair every cue across at least two channels with the same meaning on each}; a flashing light is not a translation of ``passing on your left.'' & 4 & \ud{Equitable use}; \ud{perceptible information} & P1, P3, P8, P9 \\
    2 & \textbf{Communicate intent, not presence, and prefer statements to requests}: a stated plan does not put the pedestrian in the position of refusing one. & 1, 5 & \ud{Perceptible information}; bystander standing & P1, P7, P9 \\
    3$\dagger$ & \textbf{Make speech directional and content-bearing, and deliver it before the robot acts} (``passing on your right''); audible over ambient noise, never painful. & 1, 2, 3, 5 & \ud{Perceptible information}; \ud{low physical effort} & P1, P3, P7, P9 \\
    4$\dagger$ & \textbf{Give the robot a legible status}: widely recognized symbols plus plain statements of what it is doing, with symbols carrying the load where a neighborhood's languages are many. & 5, 7 & \ud{Simple and intuitive use} & P8, P9, P10 \\
    5 & \textbf{Acknowledge and confirm}: echo interpretations back (``Okay, no problem, waiting'') so misunderstandings surface before they become collisions. & 5 & \ud{Tolerance for error} & P7, P8, P9 \\
    6 & \textbf{Repair like a fellow pedestrian}: apologize, check, reroute, and keep moving rather than looping on re-prompts. & 5 & \ud{Tolerance for error} & P2, P3 \\
    7 & \textbf{Make waiting a contract}: state what the robot is waiting for, on which side it will pass, and for how long, and announce the fallback when it times out. & 6 & Temporal legibility; \ud{size and space for approach and use} & P3, P5, P9, P11 \\
    8 & \textbf{Recognize needs without requiring performance or exposure}: detect mobility aids and their footprint on the device, without storing or transmitting what is detected; read continuing to walk as a complete signal; make explicit needs-broadcasting opt-in and privacy-scoped. Municipalities should hold operators to the accessible clear width sidewalks legally owe pedestrians. & 2, 3, 7 & \ud{Flexibility in use}; privacy-preserving recognition; bystander standing; \ud{size and space for approach and use} & P1, P2, P5, P6, P7, P8, P9, P14 \\
    \bottomrule
  \end{tabular}
\end{table*}

\section{Discussion}

Some of what participants told us is established: a bare beep under-communicates~\cite{bhat2022confused,gehrke2023observed,weinberg2023sharing,yu2024understanding}, and one size does not fit all~\cite{wobbrock2011ability,wobbrock2018ability}. What our data add are design tensions specific to a robot sharing a sidewalk with people who did not choose it: the social pressure of a polite robot request, waiting as a contract with terms, and continuing to walk as a complete answer.

\subsection{Where Universal Design Holds, Strains, and Requires Extension}
\label{sec:ud}

We applied three criteria in the deductive pass (Section~\ref{sec:analysis}). A principle \emph{holds} when participants' needs are met by its published guidelines as written~\cite{connell1997principles}. It \emph{strains} when participants endorse its goal but its guidelines presume a product a person chose and operates, so that for a bystander who chose nothing it misallocates effort, space, or disclosure. A need \emph{exceeds} the framework when no principle captures it. Given our sample (Section~\ref{sec:limitations}), these readings are exploratory; several rest on one or two participants.

\textbf{Four UD principles held essentially as written.} \ud{Equitable use} and \ud{perceptible information} were not abstractions for our participants but the content of Theme 4. Multimodal redundancy is the baseline for a working signal, not an add-on, and a redundant channel must carry the same meaning as the primary one or it is redundant in name only. \ud{Simple and intuitive use} likewise held. Participants rejected learned signal vocabularies (Theme 1) in favor of conventions already circulating on sidewalks and at crossings (Theme 5). \ud{Tolerance for error} gained a concrete repertoire: acknowledge the choice, echo the interpretation back, re-prompt across modalities, and on contact apologize and continue rather than loop for more input.

\textbf{Three principles strained.} \ud{Low physical effort} was written for products a user chooses to operate. On the sidewalk, the effort of an LMDR encounter falls on people who never opted in, and it falls unevenly: evasion for some, reflexive yielding for others, and for some the quiet effort of giving up on the exchange (Theme 3). P2's refusal (Theme 3) relocates the principle. The design question is not how little effort the interaction takes but who is made to spend it. Theme 5 sharpens this. Borrowing a human convention borrows its social weight, and P9's reluctance to ``be mean to a robot'' shows how easily courtesy becomes a lever that moves pedestrians aside.

\ud{Size and space for approach and use} similarly assumes a product's clearance envelope. A delivery robot's ``space'' is a shared resource under dispute. Waiting for one person makes the robot an obstacle to the next (Theme 6), a walker's struts or an extended cane occupy space the robot may not perceive (Theme 7), and participants reached past the robot to infrastructure itself (P2).

\ud{Flexibility in use} strained for a third reason. The principle assumes a user who can configure a product they already own. On the sidewalk, the adaptations participants wanted, tailoring to a cane, a guide dog, or a walker (Theme 7), either require the robot to infer disability from its own sensors or require the pedestrian to announce it. P2's RFID-tagged cane makes the cost concrete: flexibility purchased by disclosure is not flexibility a bystander can decline.

These strains carry risk for the people least able to evade, refuse, or go unnoticed. A design can satisfy \ud{low physical effort} as written and still move a person off the sidewalk. Yielding can be read as consent: a pedestrian who steps aside by reflex (P3) or to be polite (P9) looks, from the robot's side, like one who agreed. And adaptation that requires disclosure makes access conditional on being identified as disabled in public.

\textbf{Three demands exceeded the framework.} First, \emph{temporal legibility}. The seven principles describe an artifact at a moment. Our participants' hardest questions were about an exchange over time: how long the robot will wait, for whom, on which side it will pass, and what happens when waiting ends (Theme 6). P9's own draft of the missing announcement (``I will only move after 30 seconds, or after you're no longer in sight'') is a spec. An LMDR needs to make commitments, with terms, and make those terms perceivable.

Second, \emph{bystander standing}. UD's ``user'' chose the product; Carol chose nothing. A universal design for LMDRs must count the person who only wants to continue down the sidewalk as a first-class party to the interaction. That includes reading ``keeps walking'' as a complete answer (Theme 7) and not framing the robot's needs as requests the pedestrian is socially obliged to grant (Theme 5).

Third, \emph{privacy-preserving recognition}. The strain on \ud{flexibility in use} points past the framework entirely. Participants marked both edges of the personalization path: broadcasting one's needs via wearable identifiers exposes the person, and every input channel opened to pedestrians is an attack surface (Theme 7).

UD could carry these demands without being replaced. Bystander standing asks that each principle's ``user'' be read as anyone the product acts on, chosen or not. Temporal legibility asks for a guideline the principles lack: a product in motion should state what it will do next, for how long, and what happens when that ends. Privacy-preserving recognition would bound \ud{flexibility in use}: adaptation should not require disclosure. We offer these as directions, not tested amendments. They echo the critiques we carried into the study (Section~\ref{sec:rw-ud}): participants exceeded the framework exactly where their expertise outran principles written for buildings and products~\cite{ladner2015design,mankoff2010disability}.

\subsection{Design Recommendations for LMDR Designers, Operators, and Municipalities}
\label{sec:recs}

Our participants' proposals compose into eight recommendations, and Table~\ref{tab:recs} traces each to the themes, UD principles, and participants it draws on. Recommendations 1--6 are for designers, 7 is for designers and operators working together, and 8 crosses into policy. All eight are exploratory design directions; those marked $\dagger$ are untested with d/Deaf and hard-of-hearing pedestrians (Section~\ref{sec:limitations}).

Recommendation 8 carries a privacy tension that participants raised themselves (Theme 7). P2's RFID-tagged cane and P1's security warning mark the two ends of the risk. Onboard perception of a cane or walker (P1, P8) was their preferred middle, because it reads what is already visible on the sidewalk without broadcasting identity. Detection is still an inference about disability, and it can be wrong (P9). It should therefore run on the device, store nothing, and never be what the robot's caution depends on.

\subsection{Limitations and Future Work}
\label{sec:limitations}

Our findings carry the limits of their method. Fourteen participants across four small online groups bought cross-disability breadth at the cost of depth within any one community. That breadth is also uneven. Our sample skews toward blind and low-vision participants, and motor, cognitive, and neurodivergent experience is represented by one participant each. Some of our framework-level readings therefore rest on a single voice, and we do not claim they generalize across disability groups.

We also had no d/Deaf or hard-of-hearing participants. This is more than a gap to note. It follows from how we recruited (Section~\ref{sec:recruitment}), and it bears most directly on Theme 4: the case for redundancy across channels is made in part by hearing participants reasoning about people who were not in the room. Recommendations 1, 3, and 4 are therefore untested with d/Deaf and hard-of-hearing pedestrians.

Most participants had little or no direct LMDR experience, so much of what we report is anticipation: design-relevant, but not an account of use~\cite{shin2024delivering}. Sessions were online, and a described vignette and a facilitator-driven simulation are not an in-situ encounter, and both stimuli were design choices that shaped responses: the presence-only beep in Part~1, and in Part~2 the request framing (``May I pass by?'') that Theme 5 turns on. Participant recruitment ran through U.S.-based organizations, so our participants' sidewalks, and sidewalk politics, are American ones.

Future work should meet these limits directly: in-situ encounters with deployed robots; participation from d/Deaf, hard-of-hearing, and deafblind pedestrians; and evaluation of waiting contracts and sensor-first recognition of mobility aids on real platforms.

\section{Conclusion}

Last-mile delivery robots have arrived on infrastructure that disabled pedestrians spent decades making accessible, carrying interaction designs that assume a pedestrian who can see, hear, and step aside. Our participants asked for redundant, convention-grounded communication; repair that works like a fellow pedestrian's; waiting with legible terms; and recognition that demands neither a learned performance nor a broadcast of disability. Read against universal design's seven principles, these exploratory findings suggest that the framework's core holds, that its product-centered assumptions strain, and that it needs extending toward what shared public space requires.


\bibliographystyle{ACM-Reference-Format}
\bibliography{references}

\end{document}